\documentclass[pdflatex,sn-mathphys-num]{sn-jnl}

\usepackage{tabularx}
\usepackage{float} 
\usepackage{graphicx}%
\usepackage{multirow}%
\usepackage{makecell}
\usepackage{amsmath,amssymb,amsfonts}%
\usepackage{amsthm}%
\usepackage{array}
\usepackage{mathrsfs}%
\usepackage[title]{appendix}%
\usepackage{textcomp}%
\usepackage{manyfoot}%
\usepackage{booktabs}%
\usepackage{algorithm}%
\usepackage{algorithmicx}%
\usepackage{algpseudocode}%
\usepackage{listings}%
\usepackage{geometry}  
\usepackage{lineno}
\usepackage{minitoc}
\usepackage{titletoc}
\usepackage{fancyhdr}
\usepackage[table,xcdraw]{xcolor}
\usepackage{tikz,lipsum,lmodern}
\usepackage[most]{tcolorbox}
\usepackage{pdfpages}
\usepackage{hyperref} 
\usepackage{gensymb}
\tcbuselibrary{listings}
\usepackage{listingsutf8}
\usepackage{lineno}
\usepackage{bibunits}
\usepackage{chngcntr}
\usepackage{hyperref}
\usepackage{cleveref}

\usepackage[normalem]{ulem}
\newcommand{\stkout}[1]{\ifmmode\text{\sout{\ensuremath{#1}}}\else\sout{#1}\fi}

\theoremstyle{thmstyleone}%
\theoremstyle{thmstyletwo}%

\theoremstyle{thmstylethree}%

\begin{document}

\setlength{\bibsep}{0.5em}

\Crefname{figure}{Fig.}{Figs.}

\renewcommand\linenumberfont{\normalfont\scriptsize}
\setlength\linenumbersep{25pt}

\title[Owl·AuraID 2.0]{Owl·AuraID 2.0: An Intelligent System for Scientific Understanding and Closed-Loop Instrumentation}

\author[1,3]{\fnm{Anqi} \sur{Zou}}
\email{bigben@mail.dlut.edu.cn}

\author[1,3]{\fnm{Yu} \sur{Wang}}
\email{hastur5540@gmail.com}

\author*[2]{\fnm{Ben} \sur{Fei}}
\email{feynben@gmail.com}

\author[4]{\fnm{Yan} \sur{Chen}}
\email{cheny01@szlab.ac.cn}

\author[1,3]{\fnm{Junquan} \sur{Hu}}
\email{hujunquan0801@126.com}

\author[4]{\fnm{Peng} \sur{Yang}}
\email{yangp@szlab.ac.cn}

\author[3]{\fnm{Mengqi} \sur{Xu}}
\email{mengqi0617@mail.dlut.edu.cn}

\author[3]{\fnm{Xinru} \sur{Guo}}
\email{1103394188@mail.dlut.edu.cn}

\author[3]{\fnm{Futao} \sur{Zhou}}
\email{zft642448431@gmail.com}

\author[3]{\fnm{Zhenyu} \sur{Li}}
\email{lzylcy4139@mail.dlut.edu.cn}

\author[1,2]{\fnm{Han} \sur{Deng}}
\email{dh025@ie.cuhk.edu.hk}

\author[6]{\fnm{Chengyu} \sur{Zhang}}
\email{aegonzcy1@gmail.com}

\author[1,2]{\fnm{Hanling} \sur{Zhang}}
\email{zh025@ie.cuhk.edu.hk}

\author[1,5]{\fnm{Shaoguang} \sur{Wang}}
\email{swang440@connect.hkust-gz.edu.cn}

\author[4]{\fnm{Zelin} \sur{Wang}}
\email{wangzl@szlab.ac.cn}

\author[4]{\fnm{Fujian} \sur{Zhang}}
\email{zhangfj@szlab.ac.cn}

\author[4]{\fnm{Kai} \sur{Lu}}
\email{lukai2021@foxmail.com}

\author[4]{\fnm{Zengyao} \sur{Xing}}
\email{Xingzy@szlab.ac.cn}

\author[4]{\fnm{Lei} \sur{Chen}}
\email{chenl02@szlab.ac.cn}

\author[5]{\fnm{Weiyu} \sur{Guo}}
\email{guoweiyu96@gmail.com}

\author[3]{\fnm{Baoli} \sur{Sun}}

\author[3]{\fnm{Kun} \sur{Lu}}
\email{lukun@dlut.edu.cn}

\author[4]{\fnm{Xiaohong} \sur{Shao}}
\email{shaoxh@szlab.ac.cn}

\author[4]{\fnm{Guohua} \sur{Fan}}
\email{ghfan@njtech.edu.cn}

\author*[1,3]{\fnm{Zhihui} \sur{Wang}}
\email{zhwang@dlut.edu.cn}

\author*[1,2]{\fnm{Wanli} \sur{Ouyang}}
\email{wlouyang@ie.cuhk.edu.hk}

\affil*[1]{
    \orgname{Shenzhen Loop Area Institute},
    \orgaddress{\city{Shenzhen}, \country{China}}
}

\affil[2]{
    \orgname{The Chinese University of Hong Kong},
    \orgaddress{\city{Hong Kong}}
}

\affil[3]{
    \orgname{Dalian University of Technology},
    \orgaddress{\city{Dalian}, \country{China}}
}

\affil[4]{
    \orgname{Suzhou Laboratory},
    \orgaddress{\city{Suzhou}, \country{China}}
}

\affil[5]{
    \orgname{The Hong Kong University of Science and Technology},
    \orgaddress{\city{Hong Kong}}
}

\affil[6]{
    \orgname{North University of China},
    \orgaddress{\city{Shanxi}},
    \country{China}
}
\abstract{
Scientific characterization relies heavily on expert operators to interpret intermediate measurements, adjust acquisition parameters, and coordinate complex instrument workflows. Although recent advances in multimodal foundation models and computer-use agents have enabled automated instrument operation, existing approaches often focus on predefined procedures or interface-level actions, with limited integration of scientific-data interpretation and adaptive acquisition decisions. To address these challenges, we present AuraID 2.0, a multimodal agentic framework for autonomous scientific characterization that integrates scientific-data understanding, parameter recommendation, workflow management, and instrument execution within a unified closed-loop architecture. By continuously interpreting acquired images and spectra, AuraID 2.0 evaluates measurement quality, identifies regions of interest, and dynamically determines subsequent acquisition actions through computer-use agents or programmatic instrument interfaces. The framework supports diverse characterization workflows, including scanning electron microscopy (SEM) target localization and focusing, micro-computed tomography (micro-CT) specimen centering, transmission electron microscopy (TEM/STEM) particle tracking and energy-dispersive X-ray spectroscopy (EDS) acquisition, and X-ray diffraction (XRD) analysis-guided rescanning. Representative experiments demonstrate the feasibility of integrating scientific interpretation with adaptive instrument control across heterogeneous characterization platforms.  These results demonstrate the practical potential of transitioning scientific instrument automation from predefined execution toward data-driven, adaptive characterization, providing a foundation for more autonomous and transferable scientific experimentation.
}

\maketitle

\section{Introduction}
\label{sec:introduction}

Scientific characterization plays a fundamental role in understanding the structure, composition, and properties of materials across multiple spatial scales. Techniques such as scanning electron microscopy (SEM), transmission electron microscopy (TEM), computed tomography (CT), and X-ray diffraction (XRD) provide complementary information for materials research. However, obtaining meaningful measurements requires researchers to continuously interpret intermediate observations, evaluate data quality, and adjust acquisition strategies according to experimental objectives. These processes become increasingly complex across heterogeneous instruments and measurement conditions. Recent advances in artificial intelligence and autonomous experimentation have accelerated the development of self-driving laboratories, integrating experimental planning, execution, and analysis into iterative feedback loops \cite{canty2026selfdriving,leong2025safe}. Extending this paradigm to scientific characterization requires systems capable of understanding scientific observations and autonomously adapting instrument operations.

Large language models (LLMs), vision-language models (VLMs), and computer-use agents (CUAs) have created new opportunities for intelligent scientific instrumentation. Recent studies have explored automated laboratory protocols, experimental orchestration, and AI-driven scientific workflows \cite{angelopoulos2026prompts,yang2026experiment,protopilot2026}. In materials characterization, agent-based approaches have demonstrated capabilities in instrument operation, microscopy automation, and scientific data analysis \cite{du2026eaa,slautin2026hierarchical,yang2025automat,stemgym2026,wu2026autoxrd}. Meanwhile, advances in GUI agents have enabled interaction with existing scientific software through visual perception and executable actions \cite{qwenuiagent2026,continualgui2026}. Nevertheless, successful instrument operation does not necessarily guarantee scientifically meaningful results. An acquired image may remain out of focus, a target may be lost during magnification changes, or a spectrum may be insufficient for reliable phase identification. Such situations require scientific interpretation and adaptive decision-making beyond predefined action sequences. Recent benchmarks further highlight the challenges of executing complex scientific workflows with autonomous agents \cite{scienceboard2025,zou2026labosbench}. Bridging scientific-data understanding and instrument execution therefore remains a central challenge for autonomous characterization.

\begin{figure*}[t]
    \centering
    \includegraphics[width=\textwidth]
    {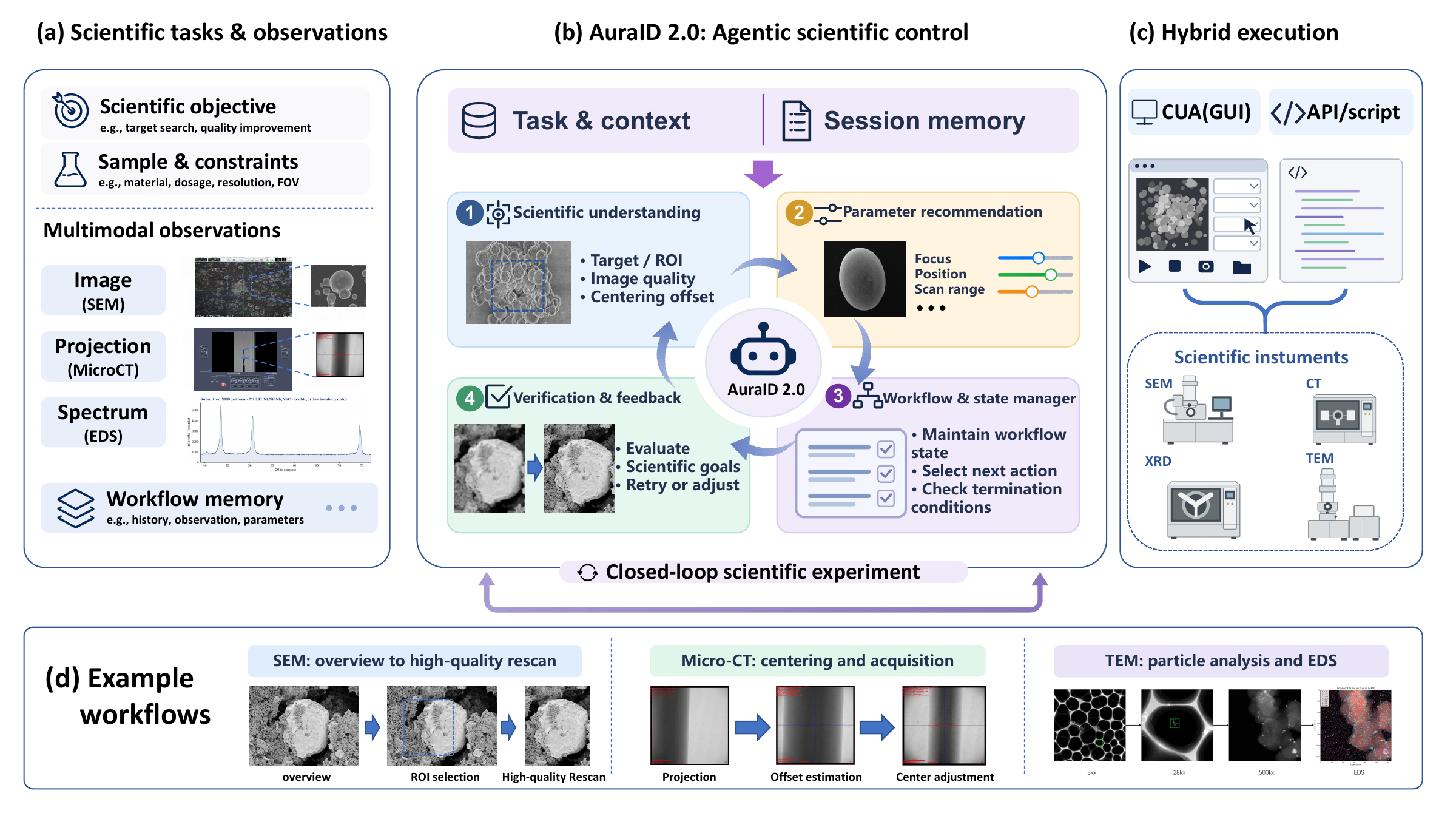}
    \caption{
    Overview of AuraID~2.0. Scientific observations and experimental objectives are transformed into task-relevant assessments and adaptive parameter recommendations. Actions are executed through CUA or API/script interfaces, while newly acquired data provide feedback for scientific verification and workflow updates. The displayed observations and instrument renderings are illustrative.
    }
    \label{fig:auraid2-overview}
\end{figure*}

Here, we present AuraID~2.0, a multimodal agentic framework that integrates scientific-data understanding, adaptive parameter recommendation, workflow management, and instrument execution into a unified closed-loop architecture. Building upon Owl-AuraID~1.0 \cite{deng2026auraid}, which established capabilities for autonomous instrument operation, AuraID~2.0 extends the control process toward observation-driven scientific decision-making. As illustrated in Figure~\ref{fig:auraid2-overview}, the framework interprets acquired images, spectra, and instrument states to identify targets, assess measurement quality, and recommend subsequent acquisition actions. A workflow manager maintains experimental objectives and execution history, while CUAs or available APIs and scripts translate decisions into instrument operations. Newly acquired observations are continuously incorporated into the feedback loop for verification and adaptive adjustment.

We demonstrate the framework through four representative scientific characterization workflows. In SEM, morphology-guided target localization and image-quality assessment support selective ROI acquisition and focusing. In micro-CT, projection feedback enables iterative specimen centering. In TEM/STEM--EDS, target tracking connects overview imaging, high-magnification observation, and elemental analysis. In XRD, spectral interpretation and refinement diagnostics guide adaptive rescanning. These workflows cover spatial localization, geometric correction, parameter optimization, target tracking, and analysis-guided reacquisition across different instruments. 
Exploratory micro-CT experiments further demonstrate autonomous specimen centering across three cases, requiring an average of 137.7 operations and 10~min~22~s per case, compared with 218 operations and 11~min~21~s for a human expert; the framework was 59~s faster and required 36.8\% fewer operations in this comparison.



\label{sec:related_work}
\section{Related Work}
\subsection{Autonomous Laboratories and Agentic Experimentation}

Autonomous laboratories have emerged as a promising paradigm for accelerating scientific discovery by integrating experimental planning, robotic execution, data analysis, and iterative optimization. Early self-driving laboratory systems primarily relied on programmable instruments, robotic platforms, and algorithmic optimization to automate experimental cycles. The A-Lab demonstrated autonomous inorganic materials synthesis by combining computational predictions, robotic experimentation, X-ray diffraction analysis, and active learning to refine synthesis conditions~\cite{szymanski2023alab}. These systems established the importance of connecting experimental outcomes with subsequent decisions, while highlighting the infrastructure required to coordinate heterogeneous laboratory components.

Recent advances in large language models (LLMs) have further expanded laboratory automation from algorithm-driven optimization toward flexible, language-guided experimentation. Coscientist demonstrated the use of LLMs for experimental design, planning, tool invocation, and autonomous chemical research~\cite{boiko2023coscientist}. More recent systems have explored structured agentic workflows for laboratory operations. From Prompts to Protocols integrates LLM-based planning with an experiment orchestration system to generate, validate, and execute laboratory protocols~\cite{angelopoulos2026prompts}. Experiment-as-Code proposes a declarative architecture that separates experimental intent from device-level execution, enabling workflow validation, resource management, and integration with instrument APIs~\cite{yang2026experiment}. Related agentic frameworks have also investigated automated protocol generation and execution through coordinated reasoning and laboratory tools~\cite{protopilot2026}.

Together, these studies demonstrate the potential of combining scientific reasoning, experimental orchestration, and physical automation. However, many laboratory platforms rely on customized robotic infrastructure, predefined device interfaces, or programmable experimental environments. Scientific characterization introduces additional challenges because experimental decisions often depend on complex visual or spectral observations, while essential instrument functionality may remain accessible only through proprietary software. Supporting autonomous characterization therefore requires not only experimental orchestration but also scientific-data interpretation and flexible interaction with heterogeneous instrument interfaces.

\subsection{Agents for Scientific Instruments}

Recent studies have begun applying multimodal and language-based agents directly to scientific instruments. In electron microscopy, TEM Agent integrates LLM-based interaction with microscope subsystems, detector control, data management, and computational resources through the Model Context Protocol (MCP), enabling complex microscopy workflows through natural-language instructions~\cite{wall2026temagent}. Experiment Automation Agents (EAA) use vision-language reasoning and instrument tools to perform microscopy operations, including focusing, feature identification, and interactive data acquisition~\cite{du2026eaa}. These developments demonstrate how scientific agents can coordinate instrument operations while incorporating information from experimental observations.

Beyond electron microscopy, hierarchical agentic automation has been investigated for scanning probe microscopy, where high-level reasoning is combined with deterministic analysis and physical control~\cite{slautin2026hierarchical}. Agent-assisted microscopy analysis and crystal structure reconstruction have also been explored through coordinated scientific tool use~\cite{yang2025automat}. Meanwhile, autonomous diffraction analysis has begun incorporating LLM agents into spectral interpretation and refinement workflows~\cite{wu2026autoxrd}. Recent discussions of thinking microscopes further envision agentic systems that participate in experimental design, iterative acquisition, and scientific hypothesis generation~\cite{jamali2026thinking}.

These studies highlight a transition from isolated instrument automation toward scientifically informed experimental control. They also reveal the importance of combining flexible reasoning with reliable numerical analysis, instrument-state awareness, and constrained execution. Emerging instrument-access protocols, including the Model Hardware Standard and Lab Agent Protocol, aim to standardize agent--instrument communication and safety management~\cite{anthropic2026mhs,lap2026}. Nevertheless, heterogeneous instrument software, vendor-specific interfaces, and modality-dependent scientific observations continue to complicate the development of reusable autonomous characterization systems.

\subsection{Scientific GUI Agents and Evaluation Benchmarks}

General-purpose computer-use agents provide an alternative approach to scientific software automation by interacting directly with graphical interfaces. Recent developments in GUI agents have improved visual grounding, action prediction, and multi-step software interaction~\cite{qwenuiagent2026,continualgui2026}. Such capabilities are particularly relevant to scientific instruments whose functions are exposed through proprietary graphical applications rather than standardized programming interfaces. However, reliable scientific operation requires more than interface navigation: agents must interpret instrument states, follow experimental constraints, and evaluate whether acquired measurements satisfy scientific objectives.

Several benchmarks have begun investigating these challenges. ScienceBoard evaluates multimodal agents across scientific workflows involving software interaction and task execution~\cite{scienceboard2025}. AFMBench, introduced alongside the Artificially Intelligent Lab Assistant (AILA), evaluates LLM agents across atomic force microscopy tasks spanning experimental planning, documentation retrieval, instrument operation, and results analysis~\cite{mandal2025afmbench}. Its findings reveal limitations in agent reliability, multi-agent coordination, and adherence to experimental instructions. STEMGym investigates sequential decision-making in autonomous scanning transmission electron microscopy~\cite{stemgym2026}, while recent microscopy-agent evaluations examine how agent architectures and operational configurations affect performance and generalization~\cite{johnson2026microscopybench}. LabOSBench further evaluates computer-use agents across 96 tasks covering eight scientific-instrument simulators, highlighting challenges in long-horizon execution, parameter adjustment, and scientific workflow completion~\cite{zou2026labosbench}.

These benchmarks reveal a persistent gap between successful interface manipulation and scientifically valid experimental outcomes. A completed sequence of actions does not necessarily produce a well-focused image, a correctly positioned specimen, or an analytically sufficient spectrum. They therefore motivate scientific-agent systems that integrate task-specific observation analysis, adaptive decision-making, execution feedback, and explicit verification within instrument-control workflows.

\section{Method}
\label{sec:method}

AuraID~2.0 couples scientific-data interpretation with instrument operation in
an iterative feedback loop. Instead of treating acquisition as the terminal
step of an automated procedure, the system evaluates the returned observation,
determines what evidence is still required, recommends the next supported
action, and verifies the result after execution. This feedback-driven
organization follows recent autonomous-characterization systems in combining
agent-level scientific reasoning with instrument tools and validated numerical
operations~\cite{du2026eaa,slautin2026hierarchical}. This section first
introduces the shared control organization and then describes its instantiation
in SEM, micro-CT, TEM/STEM--EDS, and XRD.

\subsection{Framework Overview}
\label{sec:method-overview}

At iteration $t$, let $d_t$ denote the acquired scientific data, $x_t$ the
observable instrument and interface state, $h_t$ the accumulated interaction
history, $z_t$ the current workflow stage, and $g$ the experimental objective.
Scientific-data understanding produces a task-conditioned assessment $q_t$,
which is converted into a recommended action $a_t$:
\begin{align}
q_t &= Q(d_t,x_t,h_t,z_t;g),
\label{eq:method-understanding}\\
a_t &= \pi(q_t,x_t,h_t,z_t;g).
\label{eq:method-recommendation}
\end{align}
The assessment may contain target locations, image-quality findings, geometric
offsets, or spectral-analysis outputs. The action may change an acquisition
parameter, select a new region, invoke a recovery operation, or terminate the
task. Here, $Q$ and $\pi$ describe functional responsibilities that may combine
foundation models, specialized vision or spectral modules, deterministic
algorithms, and task-specific rules; they do not imply a single shared neural
network or a universal optimizer. This separation between high-level agentic
reasoning and deterministic analysis or execution is also adopted in recent
hierarchical autonomous-microscopy systems~\cite{slautin2026hierarchical}.

The execution layer grounds $a_t$ in the control surface exposed by the current
instrument. When a programmable interface is available, a skill or generated
script invokes supported API operations. Otherwise, a Computer Use Agent (CUA)
interacts with the existing software through screenshots and mouse/keyboard
actions. The GUI-native route extends the skill-centric instrument-control
organization introduced in AuraID~1.0~\cite{deng2026auraid}. Scientific-
instrument benchmarks further show that successful interface manipulation does
not necessarily imply successful feedback-driven experimental
operation~\cite{zou2026labosbench}. After execution, the resulting data and
observable state are therefore returned to the assessment module. Scientific
acceptance is determined from the acquired evidence and task criteria rather
than inferred from successful completion of a command.

\begin{figure*}[t]
    \centering
    \includegraphics[width=\textwidth]
    {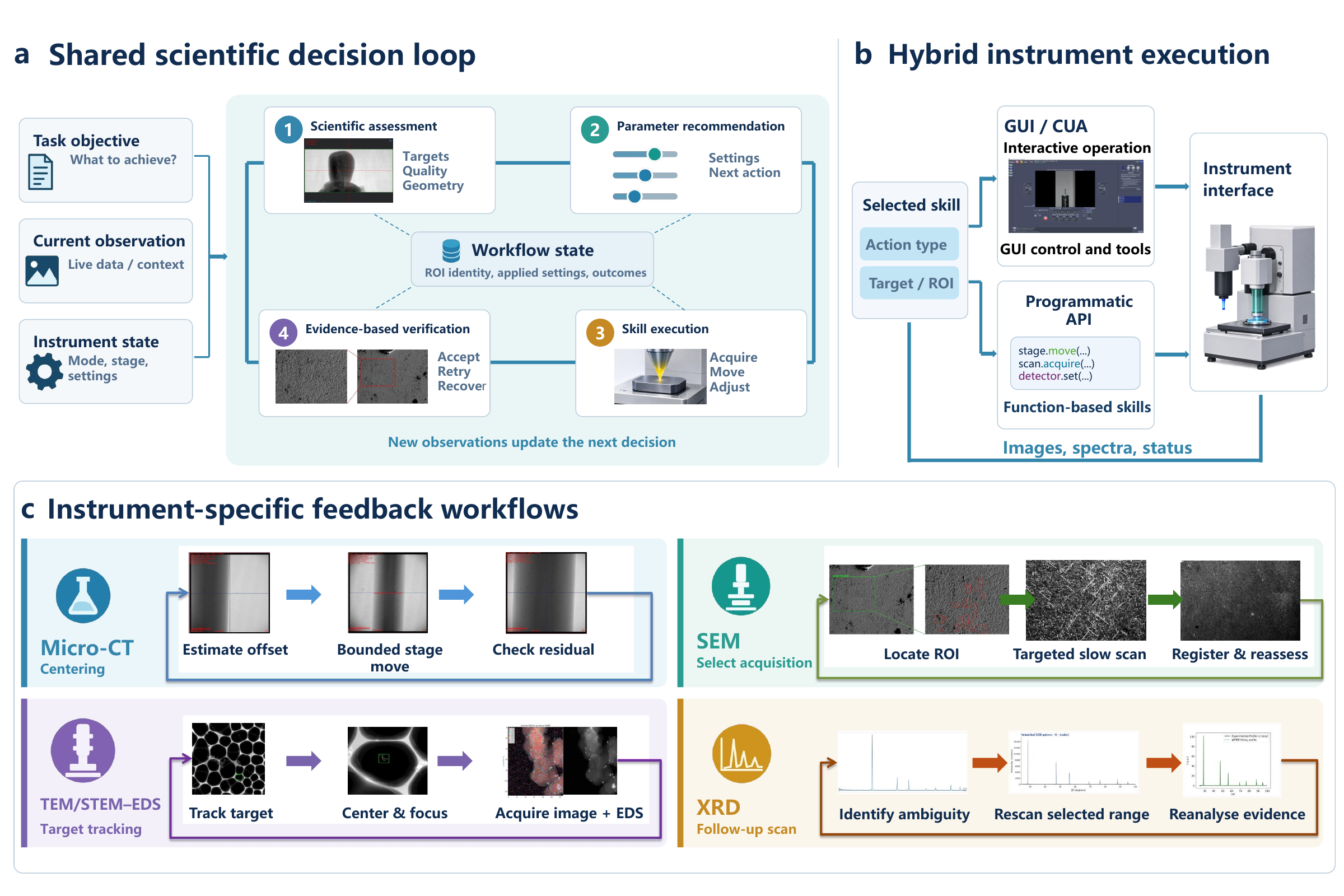}
    \caption{Overview of the AuraID~2.0 methodology. A shared closed loop
    transforms task context and scientific observations into task-specific
    assessment, parameter recommendation, hybrid execution, and evidence-based
    verification. The lower lanes illustrate workflow instantiations for
    micro-CT, SEM, TEM/STEM--EDS, and XRD. The displayed observations are
    schematic examples rather than quantitative experimental results.}
    \label{fig:auraid2-workflow}
\end{figure*}

Figure~\ref{fig:auraid2-workflow} summarizes this organization. The upper path
shows the shared loop from observation to interpretation, recommendation,
execution, and verification. The lower lanes preview how the observation,
action space, and execution route change across instruments.

\subsection{Scientific Data Understanding}
\label{sec:method-understanding-module}

Scientific-data understanding converts instrument outputs into findings that
are relevant to the current objective. Its representation is task dependent:
an ROI and its parent field of view for microscopy, an offset estimate for
micro-CT centering, or phase candidates and refinement diagnostics for XRD.
The output $q_t$ is consequently a structured assessment rather than a single
quality score.

\paragraph{Target and geometry understanding.}
For image-based tasks, AuraID~2.0 identifies regions described by the user and
relates their image coordinates to the current field of view. In the SEM and
TEM workflows, LocateAnything supplies morphology-conditioned candidate ROIs.
LocateAnything formulates visual grounding and detection through parallel
decoding of structured geometric outputs, supporting text-conditioned
localization across diverse visual inputs~\cite{wang2026locateanything}.
Coordinate transforms connect the selected region to subsequent stage or beam
operations. Each ROI retains its parent observation and acquisition context so
that the system can re-establish target identity after movement or
magnification changes. In micro-CT, the corresponding interpretation is the
direction and magnitude of specimen displacement inferred from projection
feedback.

\paragraph{Image-quality understanding.}
Image assessment first rejects observations with insufficient usable signal,
including near-black, saturated, or approximately flat images. Valid candidates
can then be compared using complementary measurements such as gradient energy,
Laplacian variance, local contrast, and directional or stripe responses.
Gradient-, Laplacian-, statistics-, and frequency-based focus measures have
different sensitivities to texture, noise, contrast, and window size; combining
them therefore provides complementary evidence rather than a universal focus
criterion~\cite{pertuz2013focus}. These measurements support focus and
astigmatism adjustment, but they are not treated as a complete definition of
scientific quality. The target must remain present and the observation must
satisfy the acquisition-specific criteria.

\paragraph{Spectral understanding.}
For EDS, the relevant products include the spectrum image, summed spectrum, and
spatial element maps associated with the selected STEM field. For XRD, the
analysis chain returns candidate phases, peak-matching evidence, refinement
diagnostics, and unresolved angular regions. Retrieval, reranking, alternative
phase hypotheses, or another acquisition may be invoked when the existing
spectrum does not sufficiently distinguish the candidates. Recent XRD-agent
systems similarly organize powder-diffraction analysis as an iterative process
of evidence inspection, action selection, refinement, and physical
validation~\cite{wu2026autoxrd}. Physics-constrained whole-pattern methods also
show the importance of enforcing diffraction consistency when decomposing
overlapping or multiphase patterns~\cite{cao2026wpem}. Internal confidence or
consistency indicators remain distinct from independently calibrated
uncertainty and experimentally verified material properties.

\subsection{Parameter Recommendation}
\label{sec:method-parameter-recommendation}

The recommendation module converts the current assessment into an action that
is supported by the instrument. Decisions are conditioned on the workflow
stage because the same observation can imply different actions at different
points in a task. For example, a low-resolution overview may be adequate for
localization but insufficient for final characterization. Recommendations may
therefore move a target, change magnification, adjust focus or astigmatism,
select a local scan region, or revise an XRD angular range and acquisition rate.
Similar observation-conditioned decisions have been demonstrated for feature
search, focusing, and interactive acquisition in vision-language-model-driven
experimental agents~\cite{du2026eaa}.

For iterative adjustment, the system compares compatible observations obtained
under candidate settings. When a task provides a scalar criterion $J$, the
best setting observed so far can be written as
\begin{equation}
i_t^\star \in
\operatorname*{arg\,max}_{i\in\mathcal{V}_t} J(d_i;g),
\label{eq:best-observed-setting}
\end{equation}
where $\mathcal{V}_t$ contains valid candidates acquired under conditions that
permit comparison. Equation~\ref{eq:best-observed-setting} describes selection
among observed states, not global optimization. If the system restores an
earlier parameter value, a new acquisition is required to verify that the
corresponding data quality has also been recovered.

Acquisition recommendations specify both where and how to collect additional
evidence. In SEM, the output contains the selected ROI and supported slow-scan
settings. In XRD, it may contain a targeted $2\theta$ interval, step size, scan
rate, or counting time. The proposed value, the value actually applied by the
instrument, and the observation returned afterward are recorded as separate
objects so that recommendation quality is not conflated with execution success.

\subsection{Workflow Memory and Hybrid Execution}
\label{sec:method-workflow-execution}

Workflow manages the task stage, target lineage, observations, recommendations,
executed actions, and verification outcomes. Its logical update is summarized as
\begin{equation}
(z_{t+1},h_{t+1}) =
\mathcal{W}(z_t,h_t,q_t,a_t,d_{t+1},x_{t+1};g),
\label{eq:workflow-update}
\end{equation}
where $\mathcal{W}$ determines whether to remain in the current stage, advance,
attempt recovery, or terminate. This notation describes the information flow;
it does not require every instrument integration to use an identical serialized
state schema. Task-manager architectures with optional long-term memory have
also been used to preserve experimental context across agent-driven and
logic-defined microscopy procedures~\cite{du2026eaa}.

Memory is especially important when the field of view changes. An ROI is linked
to the observation from which it was selected, its image coordinates, the
corresponding instrument context, and subsequent reacquisitions. If a target is
lost after movement or magnification change, the workflow can return to the
last verified observation instead of continuing from an uncertain state.
Execution failures likewise retain the task and target context required for a
later retry or human inspection.

AuraID~2.0 supports two execution routes. With an available API, skills invoke
validated instrument capabilities and, where required, a coding agent adapts an
existing acquisition script to the recommended ROI and parameter values. With
GUI-only software, the CUA reads the current interface state, locates controls,
enters supported values, and triggers acquisition. The motivation for this
hybrid design follows from the heterogeneous and frequently proprietary
instrument interfaces identified by AuraID~1.0~\cite{deng2026auraid}. Both
routes implement the same task-level decision loop, but their commands,
coordinate conventions, completion checks, and safety constraints remain
device specific.

Verification separates operational completion from scientific acceptance. An
operation may complete while producing a displaced target, a low-quality image,
or an inconclusive spectrum. Such an observation returns to assessment and can
trigger adjustment, relocalization, or reacquisition. This distinction is
important because scientific-instrument CUA evaluations report a substantial
gap between isolated GUI operations and long-horizon, feedback-driven workflow
completion~\cite{zou2026labosbench}. The workflow terminates only when the
configured task criterion is satisfied, the attempt budget is exhausted, or an
execution condition requires human intervention.

\subsection{Instrument-Specific Workflows}
\label{sec:instrument-workflows}

The shared components above are instantiated with different observations,
actions, and verification conditions. The following subsections describe the
current control logic; quantitative accuracy, efficiency, and transfer results
are evaluated separately.

\subsubsection{SEM Overview-to-ROI Acquisition}
\label{sec:method-sem}

For high-temperature-alloy characterization, the SEM workflow begins with a
fast overview acquisition. LocateAnything identifies TCP-related candidate
regions and stores each detection as an ROI together with its parent image,
acquisition metadata, and image coordinates~\cite{wang2026locateanything}.
Conditioned on the target morphology, current image quality, and acquisition
constraints, the scientific model recommends a local slow-scan configuration.
The selected region is then reacquired and registered to the overview image.
Registration enables the high-quality local result to be interpreted within the
global specimen context, while reassessment determines whether another
recommendation--acquisition round is required.

The scientific chain is shared across the two current SEM control routes. For a
Thermo Fisher SEM with a programmable interface, a skill invokes the acquisition
routine and a coding agent updates the existing scan script before execution
through the API. For the SU8600, the CUA applies the same class of recommendation
through the native software interface. These are alternative action-grounding
mechanisms; they do not imply interchangeable vendor commands or coordinate
systems.

\begin{figure*}[t]
    \centering
    \includegraphics[width=\textwidth]
    {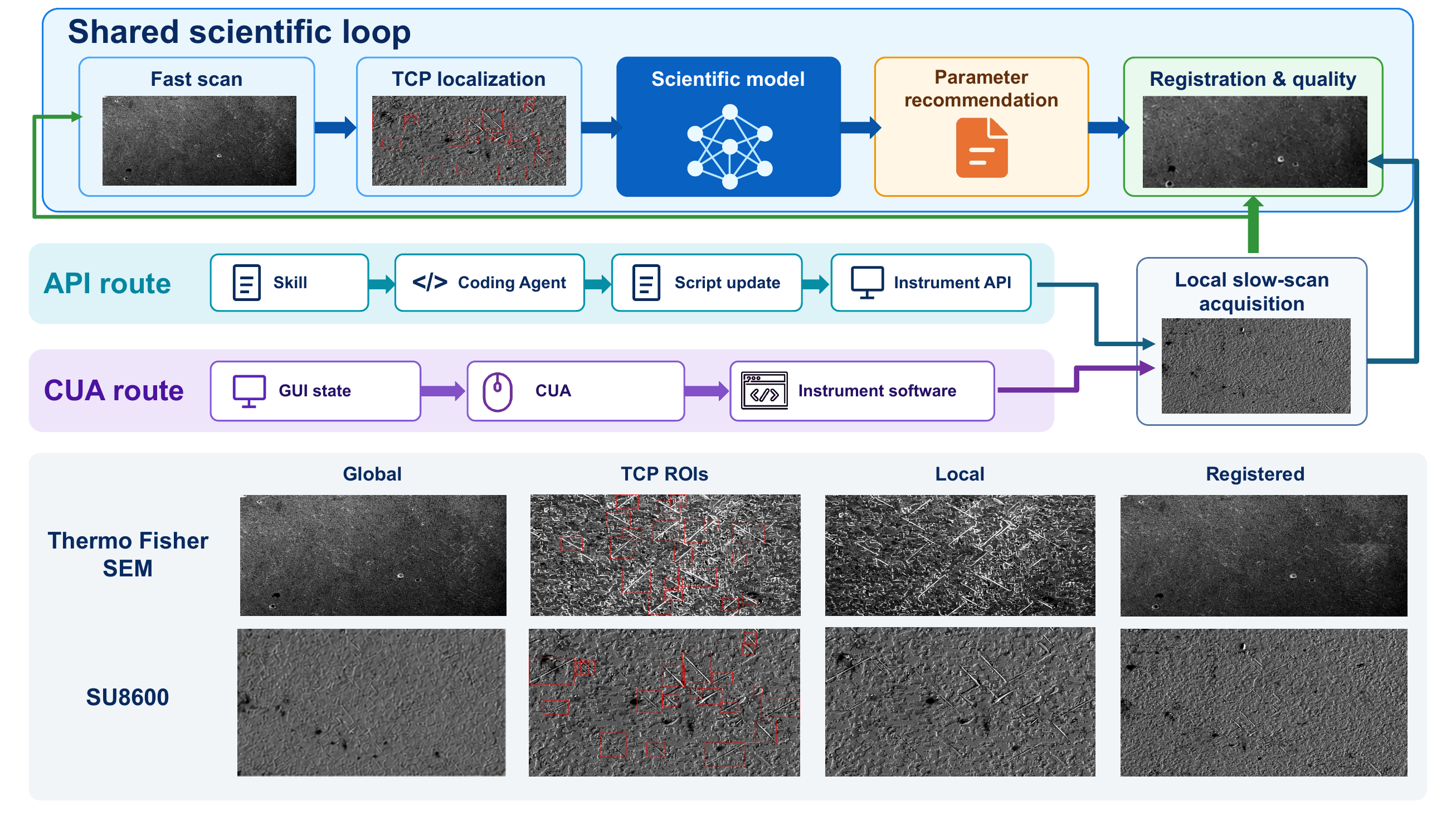}
    \caption{Closed-loop SEM overview-to-ROI acquisition. A shared scientific
    loop performs fast overview acquisition, TCP-candidate localization,
    parameter recommendation, local slow scanning, registration, and quality
    reassessment. Recommendations are executed either through a programmable
    API route or through CUA interaction with existing instrument software. The
    bottom rows provide representative Thermo Fisher SEM and SU8600 outputs and
    are not intended as a quantitative cross-instrument comparison.}
    \label{fig:sem-closed-loop}
\end{figure*}

Figure~\ref{fig:sem-closed-loop} connects the decision loop to representative
global and local acquisitions. Because the final composite can contain images
acquired with different sampling conditions, its provenance includes the source
images, ROI identities, applied settings, and coordinate transforms.

\subsubsection{Micro-CT Centering}
\label{sec:method-microct}

For micro-CT, the observation is a projection image and the principal action is
a specimen-motion command. AuraID~2.0 estimates the specimen displacement from
the current projection, recommends a direction and displacement, applies the
motion, and acquires another observation. This sequence repeats until the sample
meets the configured centering and scan-readiness conditions.

The present workflow addresses specimen positioning rather than reconstruction
or volumetric target selection. Its projection-to-motion mapping, motion limits,
and numerical acceptance tolerance are device-specific parameters that must be
reported with the experiment. Volumetric ROI selection followed by local
high-resolution rescanning is treated as a future extension rather than a
current system capability.

\subsubsection{TEM/STEM--EDS Acquisition}
\label{sec:method-tem}

The Talos workflow starts with a low-magnification scanning transmission electron microscopy (STEM) overview. Morphology-conditioned search constructs an ordered particle ROI queue with coordinates, parent-view identity, and magnification context. For each ROI, the workflow confirms and recenters the target before progressively increasing magnification. Each transition returns a feedback image that updates the target position. If tracking fails, the workflow returns to the preceding verified view and relocalizes the target.

At the final magnification, image checks establish usable brightness, dynamic range, and local structure. A broad search followed by local refinement adjusts defocus and astigmatism using complementary focus measures~\cite{pertuz2013focus}. The accepted optical state is used for final STEM imaging and energy-dispersive X-ray spectroscopy (EDS) acquisition. 

\begin{figure*}[!p]
    \centering
    \includegraphics[width=\textwidth]
    {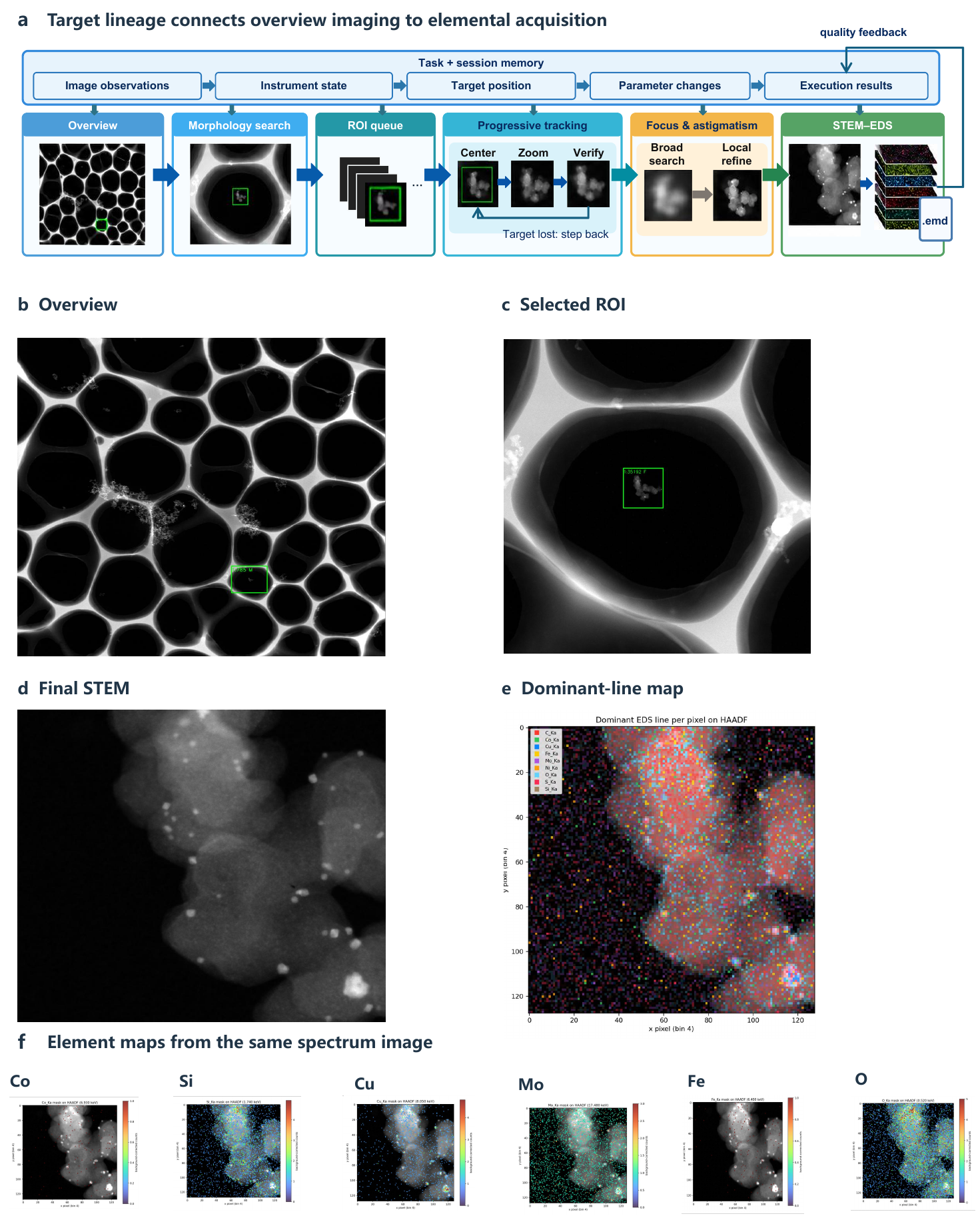}
    \caption{Closed-loop particle search and STEM--EDS acquisition on Talos.
    Task and session memory condition morphology search, ROI queuing,
    progressive target tracking, focus and astigmatism refinement, and EDS
    acquisition. The example links an overview image to the selected ROI, final
    STEM observation, dominant-line visualization, and element-resolved maps.}
    \label{fig:tem-stem-eds}
\end{figure*}

Figure~\ref{fig:tem-stem-eds} exposes the target lineage from overview search to
the final morphology and compositional outputs. Automatic crystallographic
zone-axis alignment is not included in the current workflow.

\clearpage

\subsubsection{XRD Analysis-Guided Rescanning}
\label{sec:method-xrd}

For XRD, the measured diffractogram is the observation and a supported scan
configuration is the action. The initial pattern is analyzed to obtain phase
candidates, peak-matching evidence, refinement diagnostics, and angular regions
whose uncertainty can affect the scientific conclusion. Together with sample
context and the initial acquisition settings, these outputs condition a
recommendation for the next $2\theta$ range, step size, scan rate, or counting
time. The new pattern is then analyzed and refined before the workflow accepts
the result or initiates another round.

The analysis chain organizes phase identification, whole-pattern refinement,
phase quantification, property prediction, evidence assessment, and experiment
recommendation as recoverable stages. Phase identification combines
crystal-system classification, peak alignment, chemistry-aware retrieval, and
reranking. When a single-phase hypothesis is insufficient, the workflow can
consider alternative or multiphase explanations. Structure refinement follows
the whole-pattern fitting principle established by the Rietveld
method~\cite{rietveld1969profile} and returns structural parameters and fit
diagnostics such as $R_{\mathrm{wp}}$. These diagnostics are used together with
task-specific crystallographic and physical checks rather than as an isolated
measure of validity. This distinction is consistent with recent studies showing
that numerical fit improvement alone does not ensure a physically defensible
XRD solution~\cite{wu2026autoxrd,cao2026wpem}.

\begin{figure*}[t]
    \centering
    \includegraphics[width=\textwidth]
    {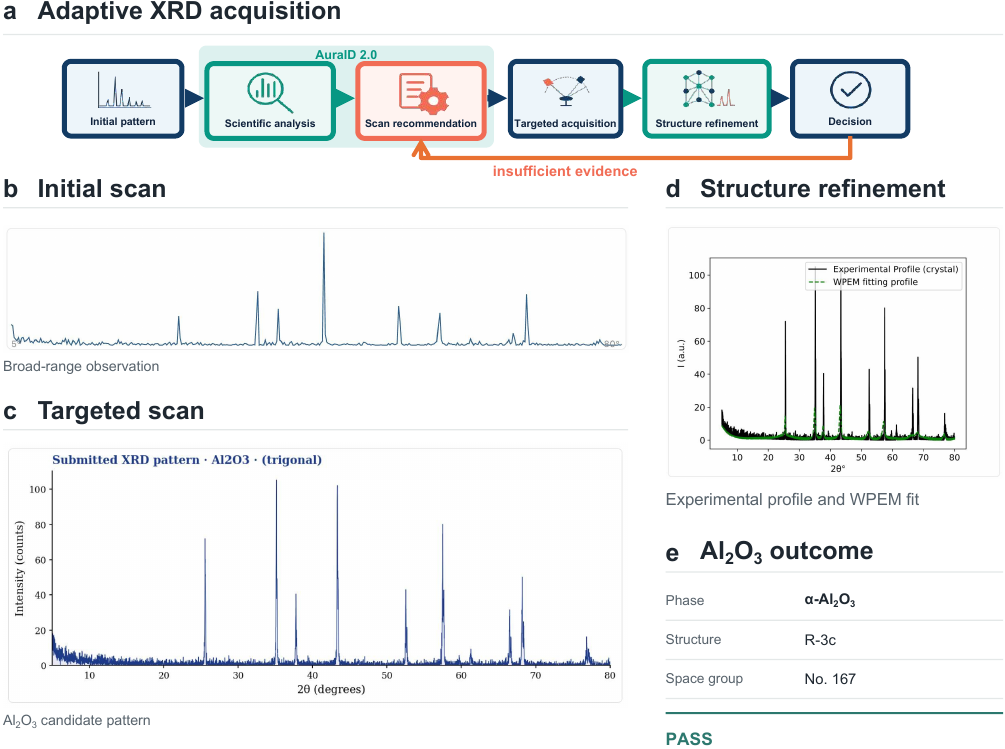}
    \caption{Analysis-guided XRD rescanning. An initial diffraction pattern is
    interpreted to generate phase hypotheses, refinement diagnostics, and a
    supported next-scan recommendation. AuraID~2.0 applies the recommended
    acquisition parameters and returns the resulting pattern for refinement and
    acceptance checking. The lower panels provide a representative workflow
    record rather than a general performance estimate.}
    \label{fig:xrd-closed-loop}
\end{figure*}

Figure~\ref{fig:xrd-closed-loop} illustrates the acquisition--analysis--
recommendation loop with a representative workflow record. Application-level
reanalysis of an existing spectrum is distinguished from a new physical scan:
a verified closed-loop round contains the recommendation, applied instrument
command, acquisition metadata, returned pattern, and refinement output.

\subsection{Evidence and Reproducibility Scope}
\label{sec:method-evidence-scope}

The four workflows share a control organization but differ in implementation
maturity and available evidence. The current materials support the described
control paths and representative cases. Reproducible quantitative evaluation
additionally requires the model checkpoints and prompts, preprocessing and
analysis configurations, parameter bounds, quality thresholds, retry budgets,
coordinate transforms, instrument-command logs, and raw scientific outputs for
each run. Execution-based scientific-instrument benchmarks likewise emphasize
controlled initial states, action traces, and task-specific verification for
reproducible evaluation~\cite{zou2026labosbench}. SEM registration accuracy,
micro-CT centering tolerance, TEM target-retention and focus statistics, and
repeated XRD acquisition records should be reported in their corresponding
experiments. Accordingly, this method defines a feedback-driven systems
framework; it does not by itself establish global optimization, universal
scientific validity, or zero-shot transfer across instruments.

\section{Experiments and Case Studies}
\label{sec:experiments}

We evaluate AuraID~2.0 through four instrument workflows that differ in their
scientific observations, action spaces, and execution interfaces. The purpose
of the evaluation is twofold. First, we examine whether scientific-data
understanding, parameter recommendation, instrument execution, and result
verification can operate as a continuous closed loop. Second, we assess whether
the shared control organization can be instantiated across heterogeneous
characterization tasks without reducing them to an identical action policy.
The available evidence includes repeated micro-CT runs, representative
end-to-end SEM and TEM/STEM--EDS cases, and multiple XRD analysis and rescanning
records. We report these evidence types separately rather than aggregating them
into a single performance score. This organization follows the broader shift
toward closed-loop autonomous laboratories, in which planning, execution,
measurement, and analysis are coordinated while retaining explicit workflow
state and experimental provenance
\cite{szymanski2023alab,fei2024alabos,liang2024amase}. It is also consistent
with recent proposals to evaluate self-driving laboratories using
baseline-aware scientific and operational metrics rather than a single task-
completion score \cite{adesiji2025benchmarking}.

\subsection{Evaluation Questions}
\label{sec:exp-questions}

We examine three questions that can be addressed using the recorded cases.
These questions concern demonstrated workflow behavior and architecture, not
statistical superiority, general success rates, or unseen-device transfer.

\paragraph{RQ1: Recorded closed-loop execution.}
Do the recorded instrument cases connect an observation and scientific
assessment to a recommended action, instrument execution, and a returned
observation within the same workflow?

\paragraph{RQ2: Alternative execution interfaces.}
Can the overview-to-ROI SEM workflow be implemented through both an API/script
route and a native-GUI CUA route in the two documented instrument cases?

\paragraph{RQ3: Shared architecture across modalities.}
Which workflow components are common to the four documented instrument
applications, and which observations and actions remain device-specific?

We do not pose a separate research question about improvements in scientific
quality or efficiency. The available records do not consistently contain
matched before/after scientific-quality measurements or comparative baselines.
We therefore report measured scientific endpoints as descriptive results,
without treating them as evidence of comparative effectiveness.

\subsection{Experiments and Case Studies}
\label{sec:experiments}

We evaluate AuraID~2.0 through four instrument workflows that differ in their
scientific observations, action spaces, and execution interfaces. The purpose
of the evaluation is twofold. First, we examine whether scientific-data
understanding, parameter recommendation, instrument execution, and result
verification can operate as a continuous closed loop. Second, we assess whether
the shared control organization can be instantiated across heterogeneous
characterization tasks without reducing them to an identical action policy.
The available evidence includes repeated micro-CT runs, representative
end-to-end SEM and TEM/STEM--EDS cases, and multiple XRD analysis and rescanning
records. We report these evidence types separately rather than aggregating them
into a single performance score. This organization follows the broader shift
toward closed-loop autonomous laboratories, in which planning, execution,
measurement, and analysis are coordinated while retaining explicit workflow
state and experimental provenance
\cite{szymanski2023alab,fei2024alabos,liang2024amase}. It is also consistent
with recent proposals to evaluate self-driving laboratories using
baseline-aware scientific and operational metrics rather than a single task-
completion score \cite{adesiji2025benchmarking}.

\subsection{Evaluation Questions}
\label{sec:exp-questions}

We examine three questions that can be addressed using the recorded cases.
These questions concern demonstrated workflow behavior and architecture, not
statistical superiority, general success rates, or unseen-device transfer.

\paragraph{RQ1: Recorded closed-loop execution.}
Do the recorded instrument cases connect an observation and scientific
assessment to a recommended action, instrument execution, and a returned
observation within the same workflow?

\paragraph{RQ2: Alternative execution interfaces.}
Can the overview-to-ROI SEM workflow be implemented through both an API/script
route and a native-GUI CUA route in the two documented instrument cases?

\paragraph{RQ3: Shared architecture across modalities.}
Which workflow components are common to the four documented instrument
applications, and which observations and actions remain device-specific?

We do not pose a separate research question about improvements in scientific
quality or efficiency. The available records do not consistently contain
matched before/after scientific-quality measurements or comparative baselines.
We therefore report measured scientific endpoints as descriptive results,
without treating them as evidence of comparative effectiveness.

\subsection{Experimental Setup}
\label{sec:exp-setup}

Table~\ref{tab:experiment-overview} summarizes the evaluated workflows. For
each run, the intended record contains the initial observation, instrument
state, model assessment, recommendation, applied action, returned observation,
and verification outcome. The SEM and TEM/STEM--EDS results currently establish
end-to-end feasibility through representative cases. The micro-CT experiment
contains three repeated centering runs under a shared task definition. The XRD
evaluation combines closed-loop rescanning cases with additional measured-
spectrum phase-analysis records.

For every workflow, the intended record contains the task specification,
initial instrument state, intermediate observations, recommended actions,
execution results, and final verification outcome. Maintaining this structured
history is important because autonomous experimentation must support inspection,
reproduction, and recovery in addition to producing a final measurement
\cite{fei2024alabos,szymanski2023alab}.

\begin{table*}[t]
    \centering
    \caption{Overview of the AuraID~2.0 experimental workflows. ``Case'' denotes
    a representative end-to-end record, whereas ``Repeated'' denotes multiple
    runs under a shared protocol.}
    \label{tab:experiment-overview}
    \small
    \setlength{\tabcolsep}{3.5pt}
    \begin{tabularx}{\textwidth}{@{}
        >{\raggedright\arraybackslash}p{2.35cm}
        >{\raggedright\arraybackslash}p{1.85cm}
        >{\raggedright\arraybackslash}p{2.15cm}
        >{\raggedright\arraybackslash}p{1.55cm}
        >{\raggedright\arraybackslash}X
        >{\raggedright\arraybackslash}p{1.45cm}@{}}
        \toprule
        Workflow & Device & Sample & Execution & Primary output & Evidence type \\
        \midrule
        SEM overview-to-ROI & Thermo Fisher SEM & Superalloy & API/script
        & Registered global--local image & Case \\
        SEM overview-to-ROI & SU8600 & Superalloy & CUA
        & Registered global--local image & Case \\
        Micro-CT centering & Micro-CT & Aluminium-alloy rod & CUA
        & Centered projection; scan-ready state & Repeated ($n=3$) \\
        TEM/STEM--EDS & Talos & Particle specimen & Skills/API
        & STEM image; elemental maps & Case \\
        XRD rescanning & Rigaku SmartLab & Powder and alloy samples & API
        & Refined phase result; scan decision & benchmark \\
        \bottomrule
    \end{tabularx}
\end{table*}

The workflows are evaluated using task-appropriate outputs. For a set of
selected microscopy ROIs, acquisition success can be summarized as
\begin{equation}
S_{\mathrm{ROI}} =
\frac{N_{\mathrm{acquired\ and\ verified}}}
     {N_{\mathrm{selected}}}.
\label{eq:roi-success}
\end{equation}
For centering, we report the number of executed steps, elapsed time, and final
center offset. For microscopy adjustment, image-quality measurements are used
only to compare compatible observations of the same target. For XRD, we report
phase interpretation, space-group consistency, formation-energy checks, and the
weighted-profile residual $R_{\mathrm{wp}}$ available in the current records.

\subsection{SEM Overview-to-ROI Acquisition}
\label{sec:exp-sem}

The SEM experiment examines whether AuraID~2.0 can combine broad-area coverage
with targeted high-quality acquisition. Each run starts with a fast overview of
a high-temperature-alloy specimen. LocateAnything identifies TCP-related
candidate regions, after which the scientific model recommends a local slow-
scan configuration. The selected region is reacquired, mapped back to the
overview coordinate system, and reassessed. Figure~\ref{fig:sem-closed-loop}
shows representative outputs for the Thermo Fisher SEM and SU8600 routes.

The two cases use the same scientific sequence but different execution
mechanisms. In the Thermo Fisher configuration, the recommended region and
settings are applied by adapting an existing acquisition script and invoking
the instrument API. In the SU8600 configuration, the CUA reads and operates the
native software interface. Both records contain a global image, TCP-candidate
localization, a local slow-scan acquisition, and a registered result. This
supports the claim that the task-level loop can be separated from the mechanism
used to ground an action on the instrument.

The current SEM evidence is qualitative. It demonstrates completion of the
global-to-local acquisition chain, but does not yet provide a repeated estimate
of $S_{\mathrm{ROI}}$, registration error, or acquisition-time reduction. A
quantitative comparison should retain the number of selected and completed
ROIs, the registration displacement or landmark error, the settings applied to
each constituent image, and the total acquisition time. These quantities are
left unreported here rather than inferred from the displayed composites.
Related autonomous microscopy studies likewise separate task completion from
measurement quality, calibration validity, and repeatability across autonomous
runs \cite{mandal2025aila,slautin2024seed}.

\noindent\textit{Evidence interpretation.} The paired SEM cases document the
same overview-to-ROI sequence through API/script and CUA execution (RQ2).
The linked localization, reacquisition, and registration records support
case-level closed-loop execution (RQ1). Their shared sequence, with
instrument-specific coordinates and commands, also informs RQ3. They do
not establish quantitative acquisition-quality gains or equal reliability
between the two execution routes.

\subsection{Micro-CT Centering}
\label{sec:exp-microct}

The micro-CT evaluation studies a repeated geometric-control task. The sample
is an aluminium-alloy rod. The three runs use the same task objective, initial
offset definition, target position, termination condition, and recording
procedure. Each run preserves the screen recording, operation log, and
intermediate observations. AuraID~2.0 repeatedly interprets the specimen
displacement in the current projection, recommends a motion direction and
magnitude, executes the adjustment, and reacquires feedback until the workflow
reaches the scan-ready state.

All three recorded runs completed the centering workflow. Run~1 required 154
steps and 11:25, terminating with a $30~\mu$m center offset; Run~2 required 132
steps and 10:31 with a $35~\mu$m offset; and Run~3 required 127 steps and 09:10
with a $27~\mu$m offset. Across the three runs, the mean elapsed time was 10:22,
the mean number of executed steps was 137.7, and the mean final offset was
$30.7~\mu$m. The decrease in time and step count is reported descriptively and
is not interpreted as a learning curve because only three runs are available.

The final offset provides an endpoint measure of centering quality. A residual-
displacement trajectory over feedback rounds would further reveal whether the
workflow converges smoothly or requires corrective reversals near the target.
A comparison with novice, expert, fixed-script, or AuraID~1.0 operation should
use the same initial offset and termination tolerance.

Although specimen centering is distinct from tomographic rotation-axis
calibration, both require geometric error to be measured explicitly rather than
inferred from workflow completion. Established tomography frameworks expose
center estimation as a reconstruction-sensitive parameter, while recent
learning-based center finders evaluate residual center error directly
\cite{gursoy2014tomopy,tang2026tomocenter}. Accordingly, the recorded offsets
are retained as endpoint measurements and are not converted into a success rate
until a device-specific acceptance tolerance is defined.

\noindent\textit{Evidence interpretation.} The three completed feedback-driven
centering sequences support RQ1 for this specific task. Projection-based
geometric state and motion commands illustrate the micro-CT specialization
of the shared workflow (RQ3). Final center offsets describe the achieved
endpoints; without matched initial offsets or a baseline, they do not
establish an improvement relative to another strategy.

\subsection{TEM/STEM--EDS Acquisition}
\label{sec:exp-tem}

The TEM/STEM--EDS case evaluates a longer workflow in which the target must be
preserved across several changes of field of view. Starting from a low-
magnification STEM overview, the morphology-conditioned search identifies a
candidate particle and inserts it into the ROI queue. The target is recentered
and reacquired through successive magnifications. After the final target is
confirmed, AuraID~2.0 checks image validity, adjusts defocus and astigmatism,
acquires the accepted STEM observation, and triggers EDS spectrum-image
acquisition. This evaluation treats automated electron microscopy as a
sequential decision problem involving target detection, target retention,
instrument-state adjustment, and analysis of newly acquired observations,
rather than as a single image-recognition step \cite{kalinin2023stem}.

Figure~\ref{fig:tem-stem-eds} presents the complete record used in this case
study. The overview and selected-ROI panels preserve the connection between the
initial field and the final target. The final STEM image supplies the spatial
reference for the dominant-line visualization and the Co, Si, Cu, S, Mo, Fe,
and O maps derived from the saved \texttt{.emd} data. The case therefore
demonstrates coordination of morphology search, target tracking, image
adjustment, and compositional acquisition within one workflow state.

This result is treated as an end-to-end case rather than a statistical
benchmark. A quantitative TEM evaluation would additionally report the number
of candidate and completed ROIs, target-retention rate across magnification
changes, relocalization attempts, image-quality change before and after optical
adjustment, EDS acquisition failures, and agreement with expert-selected
targets. The present record supports workflow feasibility but not a general
accuracy or throughput claim.

A completed EDS command is counted separately from a scientifically usable
result. The latter additionally requires a valid final STEM image, retention of
the selected target, spatial correspondence between the STEM image and element
maps, and preservation of the raw spectrum-image data. This separation between
execution success, analysis validity, and measurement quality is consistent
with recent evaluations of autonomous microscopy systems
\cite{mandal2025aila,kalinin2023stem}.

\noindent\textit{Evidence interpretation.} The linked overview-to-EDS record
provides a case-level example for RQ1. Its ROI lineage, optical settings,
and compositional data illustrate modality-specific components under RQ3.
The record does not quantify target-retention reliability or improvement
in image quality.

\subsection{XRD Analysis-Guided Rescanning}
\label{sec:exp-xrd}

The XRD evaluation considers whether the analysis result can influence a
subsequent physical acquisition. An initial diffraction pattern is supplied
together with the sample context and acquisition settings. The analysis chain
produces phase hypotheses and refinement diagnostics, after which AuraID~2.0
recommends a supported scan configuration. The returned pattern is analyzed
again and associated with its refinement and structural checks. Automated
powder-diffraction interpretation remains challenging under peak overlap,
multiphase mixtures, missing phases, preferred orientation, and
instrument-dependent mismatch. Recent systems address these difficulties using
multiple-hypothesis search, refinement-in-the-loop validation,
mismatch-tolerant learning, and phase-specific classification
\cite{fei2025dara,yadav2026radarpd,tong2026galaxi}.

\subsubsection{Representative Rescanning Cases}

\begin{figure*}[t]
    \centering
    \includegraphics[width=\textwidth]
    {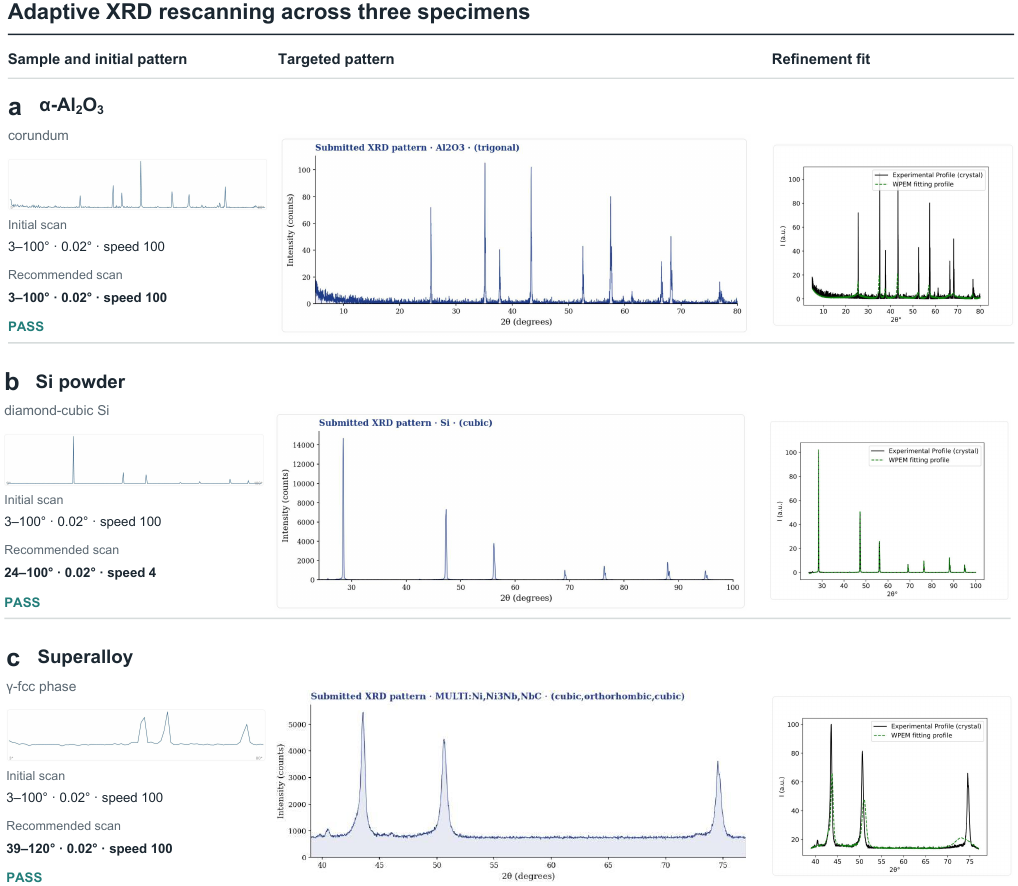}
    \caption{Representative XRD analysis-guided rescanning cases. The model
    conditions its recommendation on sample context, the initial acquisition
    settings, and the measured diffraction pattern. Each recommended scan is
    followed by structural refinement and the reported consistency checks.
    PASS refers to the stated case-level criteria rather than a universal
    certificate of phase correctness.}
    \label{fig:xrd-three-cases}
\end{figure*}

Figure~\ref{fig:xrd-three-cases} summarizes three representative cases. For
$\alpha$-Al$_2$O$_3$, the recorded recommendation retained the broad angular
range and scan rate. For Si powder, the recommendation changed the scan from
$3$--$100^{\circ}$ at speed 100 to $24$--$100^{\circ}$ at speed 4 while
retaining the $0.02^{\circ}$ step size. For the superalloy sample, the
recommended range was $39$--$120^{\circ}$ with the recorded step size and scan
rate retained. Table~\ref{tab:xrd-rescanning} lists the corresponding structural
outcomes reported in the current records.

\begin{table*}[t]
    \centering
    \caption{Initial and recommended settings in representative XRD
    scan-planning cases.}
    \label{tab:xrd-rescanning}
    \small
    \begin{tabularx}{\textwidth}{@{}l X X@{}}
        \toprule
        Sample & Initial scan & Recommended scan \\
        \midrule
        $\alpha$-Al$_2$O$_3$
        & $3$--$100^{\circ}$; $0.02^{\circ}$; speed 100
        & $3$--$100^{\circ}$; $0.02^{\circ}$; speed 100 \\
        Si powder
        & $3$--$100^{\circ}$; $0.02^{\circ}$; speed 100
        & $24$--$100^{\circ}$; $0.02^{\circ}$; speed 4 \\
        Superalloy
        & $3$--$100^{\circ}$; $0.02^{\circ}$; speed 100
        & $39$--$120^{\circ}$; $0.02^{\circ}$; speed 100 \\
        \bottomrule
    \end{tabularx}
\end{table*}

These records demonstrate that the recommendation can preserve, narrow, or
shift the acquisition range according to the sample and initial observation.
They do not isolate the contribution of each analysis agent, and the current
materials do not provide repeated acquisition times for a comparison with a
fixed full-range protocol.

\subsubsection{Phase-Analysis and Refinement Cases}

We further summarize six single- and multiphase records for which the current
materials contain a reported phase result, space-group check, formation-energy
check, and $R_{\mathrm{wp}}$. As shown in
Table~\ref{tab:xrd-phase-cases}, the reported phase interpretation passed the
configured checks in all six cases. The two-phase Mn$_2$O$_3$+RuO$_2$ record
produced separate phase assignments, while the remaining records correspond to
single-phase interpretations. The reported $R_{\mathrm{wp}}$ values range from
4.71 to 14.10.

\begin{table*}[t]
    \centering
    \caption{Reported XRD phase-analysis and refinement cases. The table
    separates space-group consistency, formation-energy difference, and
    $R_{\mathrm{wp}}$ to avoid conflating distinct checks.}
    \label{tab:xrd-phase-cases}
    \small
    \resizebox{\textwidth}{!}{%
    \begin{tabular}{@{}l l l l l r c@{}}
        \toprule
        Sample & Type & Source & Phase result &
        Space group / $\lvert\Delta E_{\mathrm{form}}\rvert$ (meV/atom)
        & $R_{\mathrm{wp}}$ & Result \\ 
        \midrule
        Mn$_2$O$_3$ + RuO$_2$ & Multiphase & Closed-loop run
        & Mn$_2$O$_3$ and RuO$_2$ separated
        & $61,136$ / $0.26,3.68$ & 4.71 & PASS \\
        CaCO$_3$ & Single phase & Closed-loop run
        & $\alpha$-CaCO$_3$ identified
        & $167$ / $3.22$ & 13.25 & PASS \\
        Ca$_3$Fe$_7$(SiO$_4$)$_6$ & Single phase
        & Measured-spectrum benchmark
        & Garnet phase identified
        & $214$ / $0.09$ & 13.19 & PASS \\
        Co$_3$(Ni$_3$S$_4$)$_2$ & Single phase
        & Measured-spectrum benchmark
        & Sulfide phase identified
        & $44$ / $1.03$ & 13.90 & PASS \\
        CaSO$_4$ & Single phase & Measured-spectrum benchmark
        & Anhydrite identified
        & $63$ / $1.91$ & 14.10 & PASS \\
        Ni(CO$_3$)$_2$ & Single phase & Measured-spectrum benchmark
        & Nickel carbonate identified
        & $66$ / $2.12$ & 12.36 & PASS \\
        \bottomrule
    \end{tabular}}
\end{table*}

The benchmark table evaluates the reported analysis outputs, whereas a physical
closed-loop claim additionally requires the recommendation and subsequent
instrument scan to be preserved in the same round-level record. We therefore
do not treat every measured-spectrum benchmark as an executed rescanning run.
Similarly, PASS indicates that a selected structural hypothesis satisfies the
configured checks for that record; it does not establish that the inferred
phase solution is globally unique. Recent automated XRD methods therefore
retain competing hypotheses and use refinement evidence to reject plausible but
inconsistent solutions \cite{fei2025dara,yadav2026radarpd}.

\noindent\textit{Evidence interpretation.} XRD cases with linked initial
patterns, recommended settings, subsequent scans, and follow-up analysis
provide case-level evidence for RQ1. Spectral interpretation and scan
recommendations inform RQ3. Measured-spectrum-only benchmarks are not
counted as rescanning executions. Reported structural checks are descriptive
endpoints rather than proof that rescanning improves refinement quality.

\subsection{Cross-Sample and Cross-Instrument Analysis}
\label{sec:exp-cross-analysis}

A central objective of AuraID~2.0 is to support scientific characterization across heterogeneous samples, instruments, and experimental workflows through a shared closed-loop control architecture. Unlike conventional automation systems that associate a predefined procedure with a specific device, AuraID~2.0 separates task-level scientific decision-making from instrument-specific execution. The experiments across SEM, micro-CT, TEM/STEM--EDS, and XRD provide representative evidence of how this architecture can be instantiated under different scientific objectives, observation modalities, and control interfaces. We analyze these results from the perspectives of sample-dependent adaptation, instrument execution, and reusable scientific decision processes.

\paragraph{Cross-sample adaptability.}
Scientific characterization workflows must accommodate variations in specimen morphology, composition, spatial distribution, and measurement requirements. Rather than prescribing identical acquisition parameters for every specimen, AuraID~2.0 incorporates sample-related information and intermediate observations into task-specific decisions. In SEM, morphology-conditioned localization identifies candidate regions in high-temperature-alloy overview images, allowing local acquisition to be directed toward selected microstructural features. In TEM/STEM--EDS, target selection and tracking similarly depend on the observed particle distribution and its spatial relationship to the current field of view. Although these workflows operate on different imaging modalities, both organize target localization and subsequent acquisition around dynamically identified regions of interest.

The XRD experiments provide more direct examples of sample-conditioned measurement decisions. Across the representative $\alpha$-Al$_2$O$_3$, Si powder, and superalloy cases, the recommendation process produces different scan configurations according to the initial diffraction observations and sample context. For $\alpha$-Al$_2$O$_3$, the original scan configuration is retained, whereas the Si and superalloy cases receive adjusted angular ranges or scan rates. Additional single- and multiphase analysis records further demonstrate the use of a common interpretation and refinement procedure for different material compositions. These results indicate that sample-dependent acquisition recommendations can be generated within a shared workflow structure. The micro-CT experiments, in contrast, involve repeated centering of an aluminium-alloy rod under a common task definition and primarily provide evidence of repeated execution rather than generalization across specimen categories. Taken together, the available cases illustrate sample-conditioned processing, while not establishing statistical generalization to previously unseen materials.

\paragraph{Cross-instrument execution.}
Scientific instruments differ substantially in their software environments, available interfaces, control commands, and coordinate representations. AuraID~2.0 addresses this heterogeneity by separating scientific task decisions from the mechanisms used to execute them. The clearest evidence comes from the two SEM implementations, which perform the same overview-to-ROI acquisition sequence through different execution routes. The Thermo Fisher SEM implementation uses acquisition scripts and instrument APIs, whereas the SU8600 implementation relies on a CUA to interact with the native graphical software. Both cases preserve the essential scientific sequence of overview acquisition, candidate localization, local slow scanning, and registration of the acquired result.

This comparison illustrates that the high-level acquisition workflow can be maintained while the underlying action interface changes. The scientific decision specifies the target region and intended acquisition conditions, whereas instrument-specific components translate these decisions into API calls, script operations, or GUI interactions. Nevertheless, coordinate transformations, command semantics, interface states, and execution feedback remain specific to each device. The evidence therefore supports cross-interface implementation of a shared task-level workflow, rather than direct transfer of an identical low-level control policy.

The other characterization workflows further demonstrate the need for instrument-dependent execution. Micro-CT centering requires geometric displacement estimation and corrective motion through the instrument interface. TEM/STEM--EDS combines target navigation, optical adjustment, and elemental acquisition through its available operational skills and interfaces. XRD translates spectral analysis into supported scan configurations executed through instrument APIs. Despite these differences, each workflow connects a scientific recommendation to an executable action and incorporates the resulting observation into subsequent processing.

\paragraph{Cross-modal scientific decision-making.}
The four characterization modalities produce fundamentally different observations, yet their workflows share a common scientific decision structure. In SEM, the relevant information includes microstructural morphology, ROI coordinates, and local image quality. In micro-CT, projected specimen displacement provides the geometric state used to determine subsequent corrections. In TEM/STEM--EDS, the workflow maintains target identity across changes in magnification and associates final imaging observations with compositional acquisition. In XRD, diffraction features, phase hypotheses, and refinement diagnostics determine subsequent measurement recommendations.

These differences demonstrate that reusable scientific autonomy does not require a universal representation of all experimental data or an identical parameter-selection algorithm. Instead, AuraID~2.0 organizes modality-specific analysis outputs into a common task-level process: interpreting the current observation, identifying the next required operation, executing the selected adjustment, and examining the returned result. This organization allows scientific objectives and feedback mechanisms to vary while preserving the overall control logic.

Importantly, the role of scientific feedback also differs across instruments. For spatial characterization, feedback primarily determines where to acquire additional information or how to maintain a selected target. For geometric correction, feedback indicates how the physical specimen should be repositioned. For diffraction analysis, feedback informs whether the acquisition configuration should be retained or modified. These cases collectively illustrate how a common closed-loop architecture can accommodate different forms of scientific evidence and action selection without forcing them into a single instrument-specific strategy.

\paragraph{Shared architecture and instrument-specific adaptation.}
The comparison identifies three reusable architectural elements. First, workflow management maintains experimental objectives, intermediate states, and action histories across successive operations. Second, scientific-data understanding connects acquired observations to task-relevant assessments. Third, the execution layer provides a common organizational interface for applying recommended actions through different instrument-control mechanisms. These elements are instantiated in all four characterization workflows.

At the same time, several capabilities remain necessarily instrument dependent. Scientific analysis relies on modality-specific image, geometric, or spectral representations; parameter recommendations depend on the available physical controls and experimental constraints; and execution requires device-specific coordinate handling, software interaction, and command validation. Consequently, the demonstrated reuse occurs primarily at the architectural and workflow levels, while specialized perception and control components remain necessary for each instrument.

Overall, the experiments show that AuraID~2.0 can organize heterogeneous characterization tasks around a shared observation--assessment--recommendation--execution--verification process. The two SEM implementations provide direct evidence of cross-interface workflow instantiation, while the micro-CT, TEM/STEM--EDS, and XRD cases demonstrate how different scientific observations and control requirements can be accommodated within the same architectural organization. The sample-dependent XRD recommendations additionally illustrate adaptive behavior across different material cases. These findings support the feasibility of a unified framework for heterogeneous scientific characterization, with cross-sample and cross-instrument applicability demonstrated at the level of representative workflows rather than universal zero-shot transfer.

\section{Limitations, Future Work, and Conclusion}
\label{sec:limitations}

AuraID~2.0 demonstrates that scientific observations can be placed inside an
instrument-control loop, but the current evidence is not equally mature across
all modalities. The micro-CT study contains three repeated runs under a shared
protocol, whereas the SEM and TEM/STEM--EDS results are representative
end-to-end cases. The XRD evaluation combines executed rescanning records with
measured-spectrum analysis cases. Future evaluation should therefore adopt
workflow-faithful, repeated protocols that preserve the initial state,
instrument state, model decision, applied action, returned observation, and
verification outcome for every round. This requirement is consistent with
recent scientific-agent benchmarks, which show that interface completion alone
does not establish experimental success~\cite{scienceboard2025,zou2026labosbench}.

\subsection{Evidence Coverage and Scientific Validation}

The next evaluation stage should report repeated task success, scientific
quality, operation count, elapsed time, recovery frequency, and expert
agreement under matched initial conditions. For SEM, this includes ROI
completion and registration error; for micro-CT, the full residual-offset
trajectory; for TEM/STEM--EDS, target retention and image-quality change; and
for XRD, round-level acquisition records paired with refinement outcomes.
Deterministic measurements should remain distinct from model confidence, and
task acceptance should be tied to an explicit experimental criterion rather
than to successful GUI execution. The same separation between high-level
reasoning and validated numerical control is emphasized in recent autonomous
microscopy systems~\cite{du2026eaa,slautin2026hierarchical}.

\subsection{Transfer Across Instruments and Samples}

The shared Workflow abstraction does not remove device-specific integration.
Coordinate systems, timing behavior, safety interlocks, calibration procedures,
and acquisition semantics still require instrument adapters. Near-term work
will formalize these adapters as typed capability manifests with explicit
parameter bounds, state checks, and recovery actions, allowing an API skill and
a CUA skill to expose the same task-level operation when both routes are
available. Emerging hardware and agent protocols provide useful design
principles for this direction, particularly typed measurements, safety state,
and resource ownership~\cite{anthropic2026mhs,lap2026}.

Sample generalization also requires broader morphology and materials coverage.
For SEM and TEM, this means expanding the target-description library and
testing localization and tracking under changes in contrast, density, support
film, and contamination. For CT, the system should progress from micro-CT
centering to cross-scale deployment on industrial CT and, subsequently,
nano-CT. For diffraction, additional single- and multiphase systems are needed
to test whether recommended scans consistently resolve ambiguous regions rather
than merely reproducing known settings.

\subsection{Toward Long-Horizon Autonomous Operation}

Moving from successful cases to 24-hour unattended operation requires explicit
watchdogs, health checks, bounded retries, checkpointed task state, and a clear
human-handoff mechanism. Every run should bind raw scientific data to the
instrument configuration, coordinate transforms, model outputs, executed
actions, and verification results. Such provenance makes recovery auditable and
allows later analysis to distinguish scientific failure from interface or
hardware failure. AuraID~1.0 established reusable operational and analytical
skills~\cite{deng2026auraid}; AuraID~2.0 extends that foundation toward
observation-conditioned control, with reliability engineering and broader
multi-instrument validation as the next step.

\subsection{Conclusion}
\label{sec:conclusion}

AuraID~2.0 advances scientific-instrument automation from executing predefined
procedures toward adapting acquisition according to the returned scientific
evidence. Its shared loop connects task context, data understanding, parameter
recommendation, hybrid CUA/API execution, verification, and persistent Workflow
state. This organization is instantiated across SEM, micro-CT, TEM/STEM--EDS,
and XRD without forcing the instruments to share an identical observation or
action representation.

The reported cases show the practical value of this separation. SEM combines
broad-area coverage with selective local acquisition through either API or GUI
control; micro-CT uses projection feedback for repeated centering; TEM/STEM--EDS
maintains target lineage from overview search to compositional acquisition; and
XRD connects spectrum interpretation to follow-up scan decisions. These results
extend the reusable instrument-access foundation of AuraID~1.0
~\cite{deng2026auraid} and address the gap between correct interface actions
and scientifically adequate outcomes highlighted by instrument-control
benchmarks~\cite{zou2026labosbench}.

In summary, AuraID~2.0 provides a unified systems framework for feedback-driven
scientific characterization: the instrument is not treated as the endpoint of
an action sequence, but as part of an iterative process in which each acquired
observation determines what should be measured next.


\backmatter

\bibliography{bib/sn-bibliography,bib/1-intro,bib/2-related-work,bib/4-result}

@misc{angelopoulos2026prompts,
  title         = {From Prompts to Protocols: An {AI} Agent for Laboratory Automation},
  author        = {Angelopoulos, Angelos and Cahoon, James F. and Alterovitz, Ron},
  year          = {2026},
  eprint        = {2605.16552},
  archivePrefix = {arXiv},
  primaryClass  = {cs.AI},
  doi           = {10.48550/arXiv.2605.16552},
  url           = {https://arxiv.org/abs/2605.16552}
}

@misc{yang2026experiment,
  title         = {Experiment-as-Code Labs: A Declarative Stack for {AI}-Driven Scientific Discovery},
  author        = {Yang, Zhenning and Chen, Yuhan and Kon, Patrick Tser Jern and Miao, Tongyuan and Lin, Hongyi and Viswanathan, Venkat and Koutra, Danai and Chen, Ang},
  year          = {2026},
  eprint        = {2605.04375},
  archivePrefix = {arXiv},
  primaryClass  = {eess.SY},
  doi           = {10.48550/arXiv.2605.04375},
  url           = {https://arxiv.org/abs/2605.04375}
}

@misc{du2026eaa,
  title         = {{EAA}: Automating Materials Characterization with Vision-Language-Model Agents},
  author        = {Du, Ming and Luo, Yanqi and Banerjee, Srutarshi and Wojcik, Michael and Popovic, Jelena and Cherukara, Mathew J.},
  year          = {2026},
  eprint        = {2602.15294},
  archivePrefix = {arXiv},
  primaryClass  = {cs.AI},
  doi           = {10.48550/arXiv.2602.15294},
  url           = {https://arxiv.org/abs/2602.15294}
}

@misc{slautin2026hierarchical,
  title         = {Hierarchical Automation of Scanning Probe Microscopy through Agentic Orchestration and Algorithmic Control},
  author        = {Slautin, Boris N. and Sanchez, Sheryl L. and Swanger, Aidan and Liu, Yu and Duscher, Gerd and Shvartsman, Vladimir V. and Ahmadi, Mahshid and Kalinin, Sergei V.},
  year          = {2026},
  eprint        = {2609.04015},
  archivePrefix = {arXiv},
  doi           = {10.48550/arXiv.2609.04015},
  url           = {https://arxiv.org/abs/2609.04015}
}

@article{canty2026selfdriving,
  title   = {The Past, Present and Future of Self-Driving Laboratories},
  author  = {Canty, Richard B. and Abolhasani, Milad},
  journal = {Nature Reviews Chemistry},
  volume  = {10},
  number  = {8},
  pages   = {523--537},
  year    = {2026},
  doi     = {10.1038/s41570-026-00847-2},
  url     = {https://doi.org/10.1038/s41570-026-00847-2}
}

@article{leong2025safe,
  title   = {Steering towards Safe Self-Driving Laboratories},
  author  = {Leong, Shi Xuan and Griesbach, Caleb E. and Zhang, Rui and Darvish, Kourosh and Zhao, Yuchi and Mandal, Abhijoy and Zou, Yunheng and Hao, Han and Bernales, Varinia and Aspuru-Guzik, Al{\'a}n},
  journal = {Nature Reviews Chemistry},
  volume  = {9},
  number  = {10},
  pages   = {707--722},
  year    = {2025},
  doi     = {10.1038/s41570-025-00747-x},
  url     = {https://doi.org/10.1038/s41570-025-00747-x}
}

@misc{protopilot2026,
  title         = {A Self-Evolving Agentic System for Automated Generation and Execution of Biological Protocols},
  author        = {Jiang, Yankai and Tang, Weiting and Sun, Haoran and Tang, Zhenyu and Hou, Yuejie and Han, Yingnan and Wang, Rubo and Yang, Yueyuxiao and Liang, Cheng and Wang, Lilong and Lou, Wenjie and Wang, Xiaosong and Bai, Lei and Yang, Meng},
  year          = {2026},
  eprint        = {2606.31763},
  archivePrefix = {arXiv},
  url           = {https://arxiv.org/abs/2606.31763},
  note          = {ProtoPilot}
}

@misc{stemgym2026,
  title         = {{STEMGym}: Benchmarking Sequential Decision-Making under Dose Budgets in Autonomous Electron Microscopy},
  author        = {Polat, Can and Serpedin, Erchin and Kurban, Mustafa and Kurban, Hasan},
  year          = {2026},
  eprint        = {2606.29592},
  archivePrefix = {arXiv},
  url           = {https://arxiv.org/abs/2606.29592}
}

@misc{qwenuiagent2026,
  title         = {{Qwen-UI-Agent} Technical Report: Toward Next-Generation Real-World Centric Foundation {GUI} Agents},
  author        = {Zhou, Hanzhang and Tong, Panrong and Zhang, Xu and Kong, Quyu and Cai, Chenglin and Xia, Tianyu and Zhang, Gongjie and Zhang, Jianan and Li, Long and Chen, Long and Wang, Lei and Dai, Gaole and Li, Pengxiang and Chen, Liangyu and Wang, Yue and Hoi, Steven},
  year          = {2026},
  eprint        = {2607.28227},
  archivePrefix = {arXiv},
  url           = {https://arxiv.org/abs/2607.28227}
}

@misc{continualgui2026,
  title         = {Continual GUI Agents},
  author        = {Liu, Ziwei and Kang, Borui and Yuan, Hangjie and Zhao, Zixiang and Li, Wei and Zhu, Yifan and Feng, Tao},
  year          = {2026},
  eprint        = {2601.20732},
  archivePrefix = {arXiv},
  url           = {https://arxiv.org/abs/2601.20732}
}

@misc{scienceboard2025,
  title         = {{ScienceBoard}: Evaluating Multimodal Autonomous Agents in Realistic Scientific Workflows},
  author        = {Sun, Qiushi and Liu, Zhoumianze and Ma, Chang and Ding, Zichen and Xu, Fangzhi and Yin, Zhangyue and Zhao, Haiteng and Wu, Zhenyu and Cheng, Kanzhi and Liu, Zhaoyang and Wang, Jianing and Li, Qintong and Tang, Xiangru and Xie, Tianbao and Feng, Xiachong and Li, Xiang and Kao, Ben and Wang, Wenhai and Qi, Biqing and Kong, Lingpeng and Wu, Zhiyong},
  year          = {2025},
  eprint        = {2505.19897},
  archivePrefix = {arXiv},
  url           = {https://arxiv.org/abs/2505.19897}
}

@article{zou2026labosbench,
  title   = {{LabOSBench}: Benchmarking Computer Use Agents for Scientific
             Instrument Control},
  author  = {Zou, Anqi and Deng, Han and Zhang, Chengyu and Hu, Junquan and
             Wang, Yu and Xing, Yuxiang and Zhang, Aokai and Zhang, Hanling and
             Liu, Zhaoyang and Fei, Ben and Wang, Zhihui and Ouyang, Wanli},
  journal = {arXiv preprint arXiv:2606.16802},
  year    = {2026},
  doi     = {10.48550/arXiv.2606.16802},
  url     = {https://arxiv.org/abs/2606.16802}
}

@misc{anthropic2026mhs,
  title        = {Previewing the Model Hardware Standard},
  author       = {{Anthropic}},
  year         = {2026},
  howpublished = {Research preview},
  url          = {https://www.anthropic.com/news/model-hardware-standard-research-preview},
  urldate      = {2026-09-16}
}

@misc{lap2026,
  title         = {{LAP}: An Agent-to-Instrument Protocol for Autonomous Science},
  author        = {Zhu, Linwu and Gao, Liqiang and Chen, Yan and Zhu, Dan and Huang, Jian},
  year          = {2026},
  eprint        = {2606.03755},
  archivePrefix = {arXiv},
  url           = {https://arxiv.org/abs/2606.03755}
}

@misc{yang2025automat,
  title         = {{AutoMat}: Enabling Automated Crystal Structure Reconstruction from Microscopy via Agentic Tool Use},
  author        = {Yaotian Yang and Yiwen Tang and Yizhe Chen and Xiao Chen and Jiangjie Qiu and Hao Xiong and Haoyu Yin and Zhiyao Luo and Yifei Zhang and Sijia Tao and Wentao Li and Qinghua Zhang and Yuqiang Li and Wanli Ouyang and Bin Zhao and Xiaonan Wang and Fei Wei},
  year          = {2025},
  eprint        = {2505.12650},
  archivePrefix = {arXiv},
  url           = {https://arxiv.org/abs/2505.12650}
}

@article{deng2026auraid,
  title   = {Owl-{AuraID} 1.0: An Intelligent System for Autonomous
             Scientific Instrumentation and Scientific Data Analysis},
  author  = {Deng, Han and Zou, Anqi and Zhang, Hanling and Fei, Ben and
             Zhang, Chengyu and Wang, Haobo and Guo, Xinru and Li, Zhenyu and
             Wang, Xuzhu and Yang, Peng and Zhang, Fujian and Guo, Weiyu and
             Shao, Xiaohong and Liu, Zhaoyang and Tang, Shixiang and
             Wang, Zhihui and Ouyang, Wanli},
  journal = {arXiv preprint arXiv:2603.29828},
  year    = {2026},
  doi     = {10.48550/arXiv.2603.29828},
  url     = {https://arxiv.org/abs/2603.29828}
}

@article{wang2026locateanything,
  title   = {{LocateAnything}: Fast and High-Quality Vision-Language Grounding
             with Parallel Box Decoding},
  author  = {Wang, Shihao and Liu, Shilong and Kuang, Yuanguo and Wei, Xinyu and
             Liu, Yangzhou and Li, Zhiqi and Man, Yunze and Chen, Guo and
             Tao, Andrew and Liu, Guilin and Kautz, Jan and Zhang, Lei and
             Yu, Zhiding},
  journal = {arXiv preprint arXiv:2605.27365},
  year    = {2026},
  doi     = {10.48550/arXiv.2605.27365},
  url     = {https://arxiv.org/abs/2605.27365}
}

@article{wu2026autoxrd,
  title   = {{AutoXRD}: Autonomous {LLM} Agents and Comprehensive Evaluation
             for Powder Diffraction Analysis},
  author  = {Wu, Yuetong and Sun, Maojun},
  journal = {arXiv preprint arXiv:2609.00070},
  year    = {2026},
  doi     = {10.48550/arXiv.2609.00070},
  url     = {https://arxiv.org/abs/2609.00070}
}

@article{cao2026wpem,
  title   = {{AI}-Driven Structure Refinement of X-ray Diffraction},
  author  = {Cao, Bin and Zhang, Qian and Feng, Zhenjie and Zhang, Taolue and
             Huang, Jiaqiang and Weng, Lu-Tao and Zhang, Tong-Yi},
  journal = {arXiv preprint arXiv:2602.16372},
  year    = {2026},
  doi     = {10.48550/arXiv.2602.16372},
  url     = {https://arxiv.org/abs/2602.16372}
}

@article{pertuz2013focus,
  title   = {Analysis of Focus Measure Operators for Shape-from-Focus},
  author  = {Pertuz, Said and Puig, Domenec and Garcia, Miguel Angel},
  journal = {Pattern Recognition},
  volume  = {46},
  number  = {5},
  pages   = {1415--1432},
  year    = {2013},
  doi     = {10.1016/j.patcog.2012.11.011}
}

@article{rietveld1969profile,
  title   = {A Profile Refinement Method for Nuclear and Magnetic Structures},
  author  = {Rietveld, H. M.},
  journal = {Journal of Applied Crystallography},
  volume  = {2},
  number  = {2},
  pages   = {65--71},
  year    = {1969},
  doi     = {10.1107/S0021889869006558}
}

@article{szymanski2023alab,
  title   = {An autonomous laboratory for the accelerated
             synthesis of inorganic materials},
  author  = {Szymanski, Nathan J. and Rendy, Bernardus
             and Fei, Yuxing and others},
  journal = {Nature},
  volume  = {624},
  pages   = {86--91},
  year    = {2023},
  doi     = {10.1038/s41586-023-06734-w}
}

@article{boiko2023coscientist,
  title   = {Autonomous chemical research with
             large language models},
  author  = {Boiko, Daniil A. and MacKnight, Robert
             and Kline, Ben and Gomes, Gabe},
  journal = {Nature},
  volume  = {624},
  pages   = {570--578},
  year    = {2023},
  doi     = {10.1038/s41586-023-06792-0}
}

@article{wall2026temagent,
  title   = {{TEM Agent}: enhancing transmission
             electron microscopy with modern {AI} tools},
  author  = {Wall, Morgan K. and Pattison, Alexander J.
             and Barnard, Edward S. and Ribet, Stephanie M.
             and Ercius, Peter},
  journal = {npj Computational Materials},
  year    = {2026},
  doi     = {10.1038/s41524-026-02103-z}
}

@article{jamali2026thinking,
  title   = {Thinking microscopes: agentic {AI}
             and the future of electron microscopy},
  author  = {Jamali, Vida and Aghazadeh, Amirali
             and Kacher, Josh},
  journal = {npj Computational Materials},
  volume  = {12},
  pages   = {149},
  year    = {2026},
  doi     = {10.1038/s41524-026-02077-y}
}

@article{mandal2025afmbench,
  title   = {Evaluating large language model agents
             for automation of atomic force microscopy},
  author  = {Mandal, Indrajeet and Soni, Jitendra
             and Zaki, Mohd and Smedskjaer, Morten M.
             and Wondraczek, Katrin and Wondraczek, Lothar
             and Gosvami, Nitya Nand
             and Krishnan, N. M. Anoop},
  journal = {Nature Communications},
  volume  = {16},
  pages   = {9104},
  year    = {2025},
  doi     = {10.1038/s41467-025-64105-7}
}

@misc{johnson2026microscopybench,
  title         = {Agentic self-driving microscopy benchmarks
                   support qualification but do not necessarily
                   generalize to unseen tasks},
  author        = {Johnson, Nathan S. and Abshire, Ian},
  year          = {2026},
  eprint        = {2608.05266},
  archivePrefix = {arXiv},
  url           = {https://arxiv.org/abs/2608.05266}
}

@article{fei2024alabos,
  author        = {Fei, Yuxing and Rendy, Bernardus and Kumar, Rishi
                   and Dartsi, Olympia and Sahasrabuddhe, Hrushikesh P.
                   and McDermott, Matthew J. and Wang, Zheren
                   and Szymanski, Nathan J. and Walters, Lauren N.
                   and Milsted, David and Zeng, Yan and Jain, Anubhav
                   and Ceder, Gerbrand},
  title         = {{AlabOS}: A Python-Based Reconfigurable Workflow
                   Management Framework for Autonomous Laboratories},
  journal       = {arXiv preprint arXiv:2405.13930},
  year          = {2024},
  eprint        = {2405.13930},
  archivePrefix = {arXiv},
  primaryClass  = {cs.RO}
}

@article{adesiji2025benchmarking,
  author        = {Adesiji, Adedire D. and Wang, Jiashuo
                   and Kuo, Cheng-Shu and Brown, Keith A.},
  title         = {Benchmarking Self-Driving Laboratories},
  journal       = {arXiv preprint arXiv:2508.06642},
  year          = {2025},
  eprint        = {2508.06642},
  archivePrefix = {arXiv}
}

@article{liang2024amase,
  author        = {Liang, Haotong and Wang, Chuangye and Yu, Heshan
                   and Kirsch, Dylan and Pant, Rohit and McDannald, Austin
                   and Kusne, A. Gilad and Zhao, Ji-Cheng
                   and Takeuchi, Ichiro},
  title         = {Real-Time Experiment--Theory Closed-Loop Interaction
                   for Autonomous Materials Science},
  journal       = {arXiv preprint arXiv:2410.17430},
  year          = {2024},
  eprint        = {2410.17430},
  archivePrefix = {arXiv}
}

@article{mandal2025aila,
  author  = {Mandal, I. and others},
  title   = {Evaluating Large Language Model Agents for Automation
             of Atomic Force Microscopy},
  journal = {Nature Communications},
  volume  = {16},
  pages   = {9104},
  year    = {2025},
  doi     = {10.1038/s41467-025-64105-7}
}

@article{slautin2024seed,
  author        = {Slautin, Boris N. and Liu, Yongtao
                   and Funakubo, Hiroshi and Kalinin, Sergei V.},
  title         = {Unraveling the Impact of Initial Choices and In-Loop
                   Interventions on Learning Dynamics in Autonomous
                   Scanning Probe Microscopy},
  journal       = {arXiv preprint arXiv:2402.00071},
  year          = {2024},
  eprint        = {2402.00071},
  archivePrefix = {arXiv}
}

@article{kalinin2023stem,
  author  = {Kalinin, Sergei V. and others},
  title   = {Machine Learning for Automated Experimentation in
             Scanning Transmission Electron Microscopy},
  journal = {npj Computational Materials},
  volume  = {9},
  pages   = {227},
  year    = {2023},
  doi     = {10.1038/s41524-023-01142-0}
}

@article{gursoy2014tomopy,
  author  = {G{\"u}rsoy, Do{\u{g}}a and De Carlo, Francesco
             and Xiao, Xianghui and Jacobsen, Chris},
  title   = {{TomoPy}: A Framework for the Analysis of Synchrotron
             Tomographic Data},
  journal = {Journal of Synchrotron Radiation},
  volume  = {21},
  number  = {5},
  pages   = {1188--1193},
  year    = {2014},
  doi     = {10.1107/S1600577514013939}
}

@article{tang2026tomocenter,
  author        = {Tang, Songyuan and Liu, Xiaoyang and Nikitin, Viktor
                   and Mittone, Alberto and Clark, Samuel J.
                   and De Carlo, Francesco},
  title         = {Tomo-Center: An AI-Based Rotation-Axis Center Finder
                   for Synchrotron Micro- and Nano-Tomography},
  journal       = {arXiv preprint arXiv:2607.09916},
  year          = {2026},
  eprint        = {2607.09916},
  archivePrefix = {arXiv}
}

@article{fei2025dara,
  author        = {Fei, Yuxing and McDermott, Matthew J.
                   and Rom, Christopher L. and Wang, Shilong
                   and Ceder, Gerbrand},
  title         = {{Dara}: Automated Multiple-Hypothesis Phase
                   Identification and Refinement from Powder
                   X-Ray Diffraction},
  journal       = {arXiv preprint arXiv:2510.19667},
  year          = {2025},
  eprint        = {2510.19667},
  archivePrefix = {arXiv}
}

@article{yadav2026radarpd,
  author        = {Yadav, Lalit and Cheng, Yongqiang and Doucet, Mathieu},
  title         = {Automated Multiphase Identification and Refinement
                   in Powder Diffraction Using Mismatch-Tolerant
                   Machine Learning},
  journal       = {arXiv preprint arXiv:2605.12478},
  year          = {2026},
  eprint        = {2605.12478},
  archivePrefix = {arXiv}
}

@article{tong2026galaxi,
  author        = {Tong, Xinyang and Jin, Ethan and Xu, Jiahan
                   and Rao, Aditya and Jiang, Pengcen
                   and Szymanski, Nathan J.},
  title         = {Scalable Machine Learning Framework for Multiphase
                   Identification from Powder X-Ray Diffraction},
  journal       = {arXiv preprint arXiv:2609.06908},
  year          = {2026},
  eprint        = {2609.06908},
  archivePrefix = {arXiv}
}


\end{document}